\documentclass[10.5pt]{article}

\usepackage{techreport}

\newcommand{\githuburl}{\href{https://github.com/SeeleAI/BlenderArena}{\footnotesize\texttt{https://github.com/SeeleAI/BlenderArena}}}
\newcommand{\hfurl}{\href{https://huggingface.co/datasets/SEELE-AI/BlenderArena}{\footnotesize\texttt{https://huggingface.co/datasets/SEELE-AI/BlenderArena}}}
\newcommand{\weburl}{\href{https://www.seeles.ai/research/blender-arena}{\footnotesize\texttt{https://www.seeles.ai/research/blender-arena}}}

\begin{document}

\reporttitle
  {BlenderArena: A Professional-Pipeline Benchmark for 3D Agents}
  {Seele AI Team\textsuperscript{*}}
  {%
    \renewcommand{\arraystretch}{1.15}%
    \begin{tabular}{@{}l@{\hspace{10pt}}l@{}}
      \textbf{Code \& Harness:}             & \githuburl \\
      \textbf{Project Page \& Leaderboard:} & \weburl \\
      \textbf{Dataset \& Benchmark:}        & \hfurl \\
    \end{tabular}\\[4pt]
    {\footnotesize\textsuperscript{*}Full list of contributors is provided in Section~\ref{sec:contributors}.}%
  }
  {December 2026}

\begin{abstractbox}
\noindent{\sffamily\bfseries\color{trAccentDark}Abstract}\par\vspace{3pt}
\small
Recent advances in frontier models have sparked growing interest in 3D content creation and editing, yet existing benchmarks largely measure isolated operations or superficial visual similarity rather than production readiness. In real game and film pipelines, a 3D deliverable can appear visually plausible while violating underlying topology, UV, material, rigging, deformation, or exchange constraints required by downstream artists and runtimes. To bridge this gap, we introduce \textbf{BlenderArena}, a professional-pipeline benchmark that evaluates 3D agents on end-to-end production handoffs within individual technical-art (TA) stages inside a controlled Blender environment. Spanning \textbf{7 Domains}, \textbf{20 Tracks}, and \textbf{202 Tasks} across individual objects, multi-part scenes, and articulated characters, BlenderArena is constructed via an Expert-in-the-Loop co-design protocol: TA experts define production scopes and author seed tasks, AI assistants expand task--evaluator drafts, and iterative expert review with reproducible package replay screens 416 candidates down to 202 studio-realistic tasks. Each task is scored solely on its final deliverable by a task-specific evaluator that remains open to diverse workflows while strictly verifying structural, semantic, visual, and downstream usability contracts.

Evaluating seven frontier models across all 202 Tasks (1,414 runs and 77,872 tool calls) reveals sharp operation-level specialization rather than a uniform 3D capability ranking. While leading models excel on explicit, brief-driven modeling, shape editing, and standardization tasks, all systems hit steep ceilings on multi-constraint handoffs requiring implicit correspondence inference---particularly rigid-part assembly and cross-skeleton motion retargeting. Trajectory, failure, and controlled ablation analyses expose two opposite stopping errors (\emph{analysis without commitment} versus \emph{commitment without verification}), show that the relationship between feedback structure, solver wall time, delivery, and final score varies strongly across tasks, and find that enabling intermediate visual observations on 154 non-reference-mandatory Tasks yields small positive aggregate point estimates ($+2.65$ without MCP and $+0.36$ with MCP, both 95\% CIs spanning zero; largest Domain gain in LookDev at $+10.76$) alongside a coupled Blender MCP tool-and-instruction intervention.
\end{abstractbox}

\begin{figure}[!htbp]
  \centering
  \includegraphics[width=0.90\linewidth]{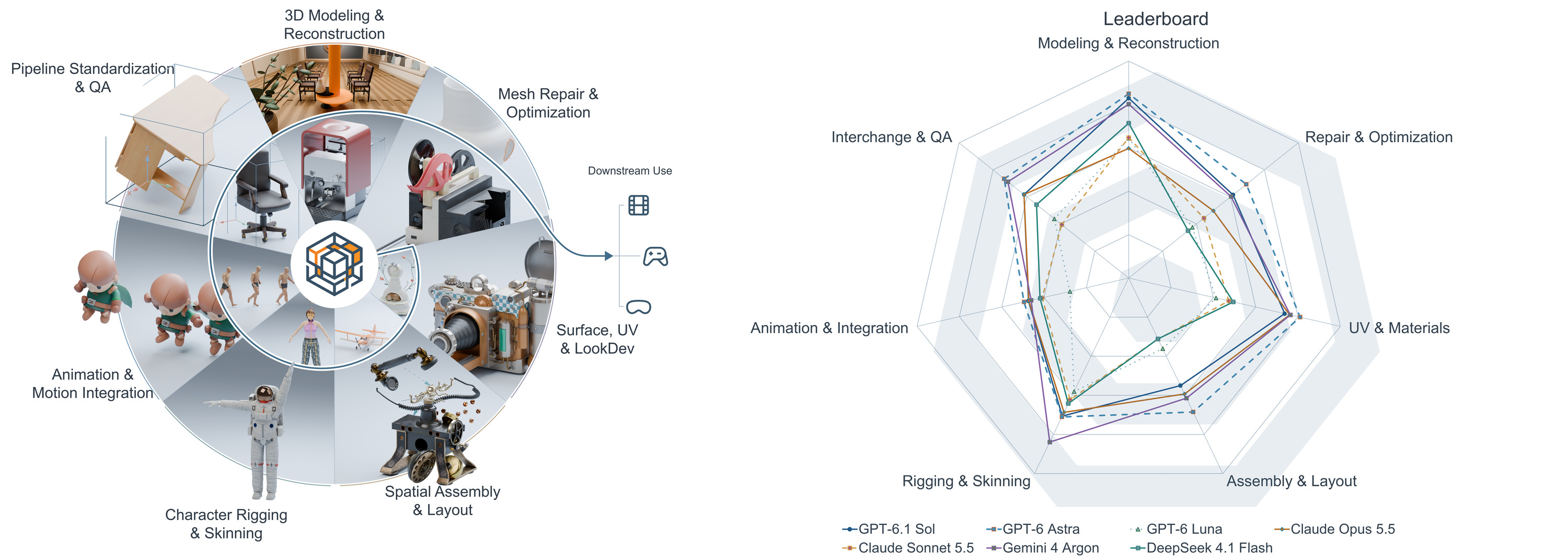}
  \caption{\textbf{BlenderArena at a glance.}
  \textbf{(Left)} Representative production assignments span seven professional technical-art Domains inside a controlled Blender environment, progressing from briefs, references, and input assets to verifiable deliverables ready for downstream artists and runtimes.
  \textbf{(Right)} Capability profiles of seven frontier models evaluated across 202 Tasks on a shared 0--100 scale.}
  \label{fig:teaser}
\end{figure}
\clearpage

\section{Introduction}
\label{sec:intro}

Frontier multimodal and coding agents have rapidly progressed from generating static images and short scripts to manipulating complex, stateful Digital Content Creation (DCC) software such as Blender. Yet a wide gap separates producing a visually plausible render from delivering an asset that can enter a real game or film pipeline. In studio production, Technical Artists (TAs) translate briefs, visual references, and existing assets into structured deliverables that must remain editable and reliable for downstream artists and real-time engines. A mesh, rig, or scene can look convincing from a fixed camera while silently violating manifold topology, UV packing rules, material graphs, coordinate transforms, deform-bone coverage, animation timing, or exchange conventions---and off-the-shelf automated operators often satisfy nominal caps while destroying surface detail or structural integrity.

Existing 3D agent benchmarks typically isolate single operators, narrow modalities, or render-level similarity rather than coupled production contracts (see Appendix~\ref{app:positioning} for a detailed comparison). To close this gap, we introduce \ba{}, a professional-pipeline benchmark that evaluates 3D agents on \textbf{end-to-end production handoffs within individual technical-art stages} inside a controlled Blender environment (Figure~\ref{fig:teaser}). \ba{} spans \textbf{7 Domains}, \textbf{20 Tracks}, and \textbf{202 Tasks} across individual objects, multi-part scenes, and articulated characters. Through an \textbf{Expert-in-the-Loop co-design protocol}, TAs define production scopes and author 20 seed Tasks, AI assistants expand Task--evaluator drafts, and iterative expert review with deterministic package replay screens 416 candidates down to 202 released Tasks. Each Task grades strictly the final deliverable against structural, semantic, visual, and downstream usability contracts while remaining open to diverse valid construction workflows.

\begin{takeawaybox}[Headline Empirical Findings Across Seven Frontier Models]
\begin{itemize}
  \item \textbf{Sharp stage-level specialization:} Across 202 Tasks (1,414 runs), GPT-6 Astra leads overall (70.7 Micro / 71.2 Track-macro), followed by Gemini 4 Argon (67.8 / 68.5) and GPT-6.1 Sol (65.2 / 65.6), yet no single model dominates all stages---Argon sweeps all three rigging Tracks (83.9 Domain mean), while Claude Opus 5.5 leads relational layout (93.1) and LOD optimization (79.5).
  \item \textbf{Steep ceilings on implicit correspondence:} All models perform strongly on explicit, verifiable edits (e.g., 76.1--90.5 on instruction-driven shape editing), but hit steep ceilings whenever handoffs require inferring implicit geometric or skeletal correspondences under coupled constraints---especially rigid-part assembly (best Track mean 46.4) and cross-skeleton motion retargeting (best Track mean 34.3).
  \item \textbf{Two dominant stopping errors:} Among 135 zero-score runs, 123 (91.1\%) exhibit two opposite stopping patterns---\emph{analysis without commitment} (64 two-hour no-output timeouts, 61 never writing to \code{output/}) and \emph{commitment without verification} (59 delivered zeros, 51 stopping within 30 minutes and 29 claiming completion despite failing acceptance contracts)---with the remaining 12 comprising other non-delivered runs.
  \item \textbf{Task-dependent co-variation of feedback, time, and delivery:} How wall time, delivery, and score relate varies sharply with intermediate feedback structure---in rigging (continuous pose and weight checks), all 210 runs deliver with zero timeouts and Argon outscores Astra by 12.92 points at $3.11\times$ median wall time, whereas domains with discrete, coupled predicates (repair, UV, rigid assembly) absorb 78.4\% of all timeouts.
  \item \textbf{Tool reliability does not imply production quality:} Agents execute 77,872 tool calls at a 97.0\% success rate (mostly headless \code{blender --background} Python), yet the highest call-success model (GPT-6 Luna, 98.3\%) scores lowest overall (43.5 Micro). Controlled paired ablations over 154 non-reference-mandatory Tasks show small positive aggregate point estimates from intermediate visual observations ($+2.65$ without MCP; $+0.36$ with MCP; both 95\% CIs spanning zero) despite raising median wall time by 41.7\%--63.7\% and tokens by 23.4\%--43.9\%, with the largest observed Domain-level gains in appearance-driven LookDev ($+10.76$); a coupled Blender MCP tool-and-instruction intervention helps only when paired with contract-aligned verification.
\end{itemize}
\end{takeawaybox}

\section{The BlenderArena Benchmark}
\label{sec:benchmark}

\ba{} models each Task as an end-to-end production handoff within an individual technical-art stage grounded in real game and film pipelines. Every Task supplies the concrete inputs a TA receives in studio practice---a production brief, relevant visual references or engineering tolerances, and an initial asset or scene state (or empty scene)---and grades solely the \textbf{final deliverable} (a native Blender asset package, engine-ready export, or structured QA diagnosis report) inside an isolated verifier container.

\begin{figure}[!t]
  \centering
  \includegraphics[width=0.9\linewidth]{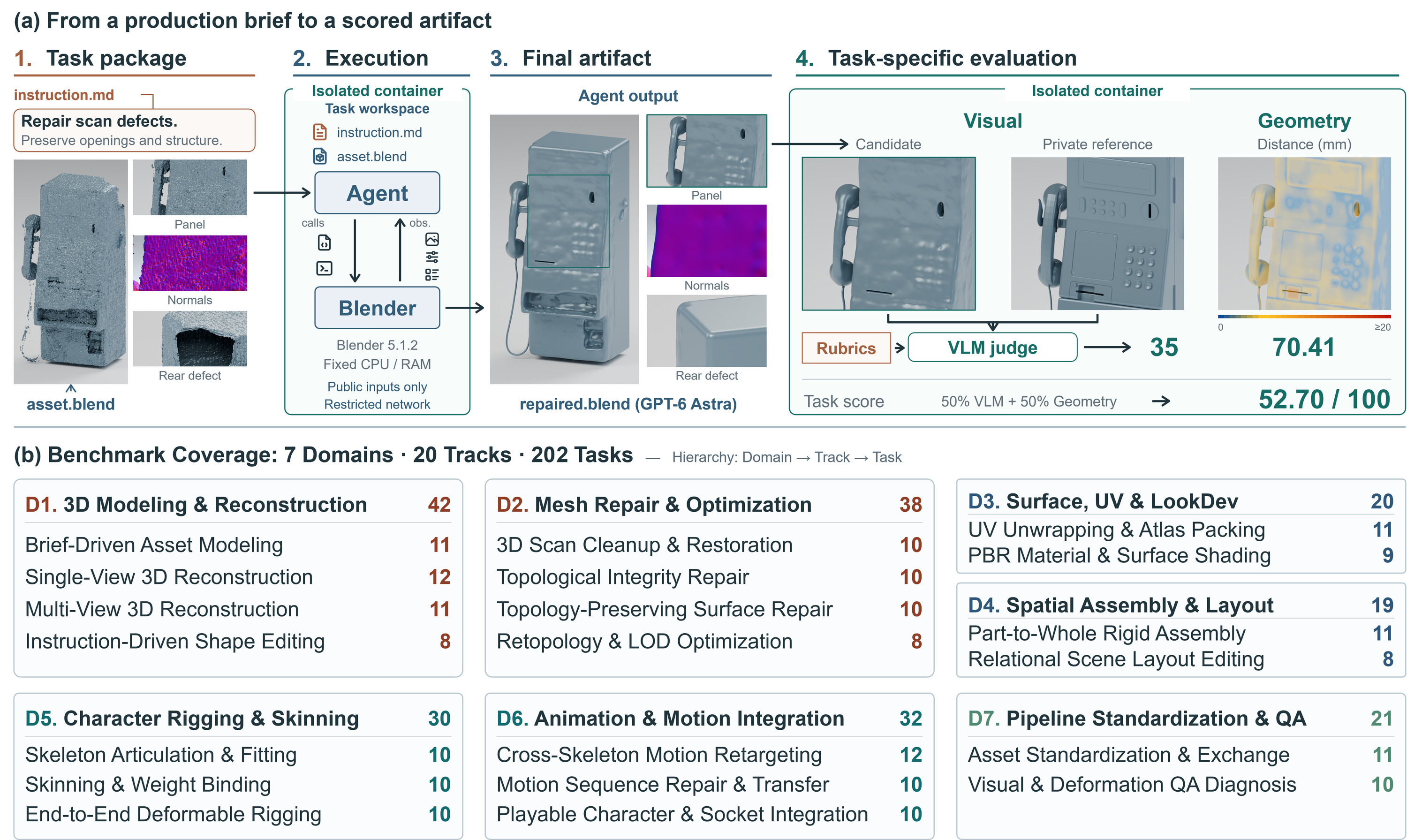}
  \caption{\textbf{Benchmark pipeline and coverage.}
  \textbf{(a)} A scan-repair assignment progresses from a brief and damaged mesh to an agent deliverable graded by isolated visual and geometric checks.
  \textbf{(b)} \ba{} spans 7 Domains, 20 Tracks, and 202 Tasks across objects, scenes, and articulated characters.}
  \label{fig:benchmark_overview}
\end{figure}

\subsection{Scope, Taxonomy, and High-Friction Coverage}
\label{sec:scope}

\ba{} organizes studio responsibilities into a three-level hierarchy of \textbf{7 Domains}, \textbf{20 Tracks}, and \textbf{202 Tasks} (Figure~\ref{fig:benchmark_overview}), prioritizing high-friction assignments that expose the limits of both manual production and naive built-in operators. For example, Figure~\ref{fig:lod_and_ta}a illustrates Level-of-Detail (LOD) optimization under strict triangle budgets: automatic decimation satisfies the polygon cap instantly yet destroys silhouette clarity and shell integrity, whereas a production-ready agent must balance budget compliance against visual and structural fidelity.

\subsection{Expert-in-the-Loop Co-Design and Evaluator Calibration}
\label{sec:authoring}

\begin{figure}[!t]
  \centering
  \includegraphics[width=0.92\linewidth]{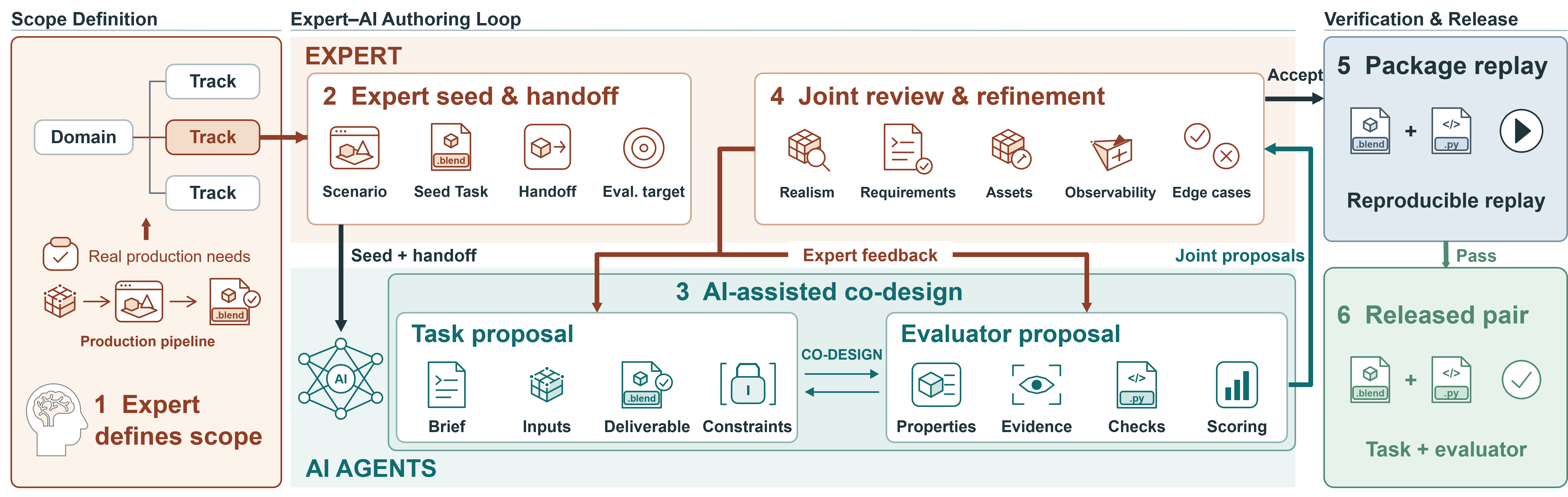}
  \caption{\textbf{Expert-in-the-Loop benchmark construction.}
  TAs define scopes and 20 seed Tasks, AI assistants expand Task--evaluator drafts, and iterative expert review with deterministic package replay screens 416 candidates down to 202 released Tasks.}
  \label{fig:authoring}
\end{figure}

To ground task realism and verification fidelity in studio standards, \ba{} is constructed through an iterative \textbf{Expert-in-the-Loop co-design protocol} (Figure~\ref{fig:authoring}). TAs author scope specifications and one seed Task per Track; separate AI authoring assistants (strictly disjoint from the benchmarked models) expand drafts into candidate Task packages and verification scripts; and TAs audit every candidate jointly for brief clarity, edge-case loopholes, and deterministic package replay. Across the full cycle, \textbf{416 candidate Tasks} were screened down to \textbf{202 released Tasks (48.6\% yield)}, with released briefs undergoing \textbf{4--5 revision rounds} and evaluators \textbf{3--4 rounds} of calibration. All human TA involvement occurs strictly offline during construction; evaluation at test time is 100\% automated.

\begin{figure}[!htbp]
  \centering
  \begin{minipage}[b]{0.46\linewidth}
    \centering
    \includegraphics[width=\linewidth]{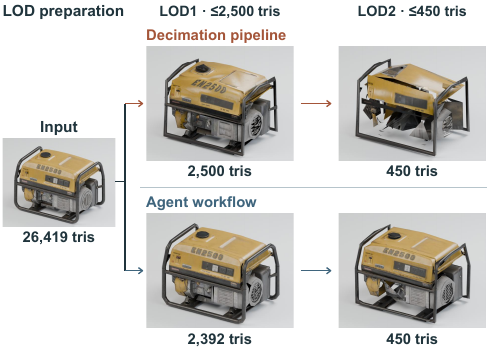}
    \par\vspace{1pt}{\footnotesize\sffamily\textbf{(a)} High-friction LOD optimization (T2.4)}
  \end{minipage}\hfill
  \begin{minipage}[b]{0.51\linewidth}
    \centering
    \includegraphics[width=\linewidth]{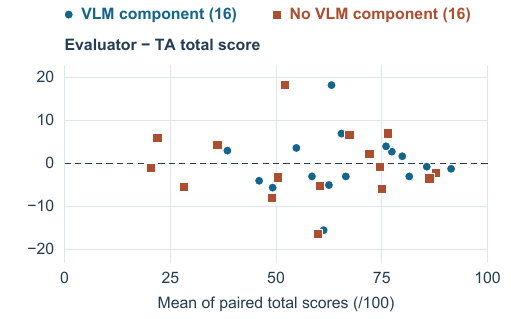}
    \par\vspace{1pt}{\footnotesize\sffamily\textbf{(b)} Automated evaluator vs.\ independent TA grades}
  \end{minipage}
  \caption{\textbf{Production difficulty and evaluator calibration.}
  \textbf{(a)} Under fixed triangle caps (2,500 LOD1; 450 LOD2), automatic decimation meets polygon targets mechanically while collapsing silhouette and shell structure, highlighting the engineering judgment required of 3D agents.
  \textbf{(b)} Across 32 randomly sampled non-seed Tasks (18 Tracks), automated evaluators match independent TA grades with 5.54-point MAD, $-0.25$ signed bias, and 28/32 pairs within 10 points.}
  \label{fig:lod_and_ta}
\end{figure}

\paragraph{Deliverable-centric grading and TA agreement.}
Each Task grades only the final artifact on a $[0, 100]$ scale inside an isolated verifier container, combining deterministic geometry/topology/scene checks, machine measurements, fixed evidence renders, and calibrated VLM judgments as required while accepting diverse valid workflows (see Appendix~\ref{app:worked_example} for a complete worked scan-repair scoring walkthrough). Hard-gate breaches are isolated prior to graded quality scoring, and runs where automated grading cannot complete are excluded from score averages rather than conflated with deliverable quality (Section~\ref{sec:protocol}). To validate automated scoring beyond seed tasks, we randomly sampled \textbf{32 non-seed Tasks across 18 Tracks} and compared automated evaluator scores on GPT-6.1 Sol submissions against independent TA grades (Figure~\ref{fig:lod_and_ta}b): automated evaluators achieve a \textbf{5.54-point MAD}, a near-zero \textbf{$-0.25$-point signed bias}, and \textbf{28/32 (87.5\%)} agreement within 10 points. All 116 third-party assets (51 CC0 1.0, 65 CC BY 4.0) and 26 author-created assets are summarized by source and license in Appendix~\ref{app:provenance}.

\section{Evaluation Setup and Scoring Protocol}
\label{sec:setup}

\paragraph{Evaluated models and sandboxed harness.}
We evaluate seven frontier models across all 202 Tasks (1,414 model--Task pairs): \textbf{GPT-6 Astra}, \textbf{Gemini 4 Argon}, \textbf{GPT-6.1 Sol}, \textbf{Claude Opus 5.5}, \textbf{DeepSeek 4.1 Flash}, \textbf{Claude Sonnet 5.5}, and \textbf{GPT-6 Luna}. All systems run through a uniform Codex CLI harness orchestrated by Harbor~\cite{Harbor_Framework} at matched \code{max} reasoning effort and temperature \code{1}, with shell, Python, Blender CLI, and optional Blender MCP tooling available (ablated in Section~\ref{sec:ablations}). Each Task layers its public brief and inputs onto a pinned \textbf{Blender 5.1.2} Docker base image inside a solver container provisioned with 4 vCPUs, 16 GiB RAM, and shared access to an NVIDIA RTX 3090 (24 GiB VRAM, up to two concurrent containers). After completion or reaching the \textbf{two-hour wall-clock cap} (no hard token or turn limits), Harbor transfers only \code{/app/output} to a fresh, isolated verifier container running on a separate GPU pool with private ground-truth checks.

\paragraph{Aggregation, scoring protocol, and frozen snapshot.}
\label{sec:protocol}
We report \textbf{Micro average} (equal weight per scored Task) and \textbf{Track-macro average} (equal weight per Track across all 20 Tracks) on the 0--100 scale; Domain profiles average constituent Track means equally. Scores on the 0--100 scale quantify graded progress toward production requirements rather than binary pass/fail. Runs that fail to produce a valid deliverable---including wall-clock timeouts or unrecovered runtime errors after up to two execution retries---receive a numeric \textbf{0}, whereas runs where automated evaluation cannot complete cleanly are flagged as \textbf{unscored} and excluded from denominators; completed submissions are never retried for score improvement.

All tables and analyses use a single frozen evaluation snapshot of \textbf{1,414 cells} (November 17, 2026 release): \textbf{1,261 positive scores}, \textbf{135 numeric zeros}, and \textbf{18 unscored cells} (16 in D1, 1 in D2, 1 in D3; per-model effective denominators appear in Table~\ref{tab:experiment_overall}), defining the 192/202 all-model paired subset and 199/202 Argon--Astra paired subset. Post-freeze diagnostic re-evaluations and reruns of unresolved or error-terminated cells confirm ranking stability, shifting per-model Micro means by at most $+0.50$ points and leaving the seven-model ordering completely unchanged under both Micro and Track-macro aggregation.

\section{Main Benchmark Results}
\label{sec:results}

\subsection{Overall Rankings, Domain Profiles, and Resource Trade-Offs}
\label{sec:overall_results}

\begin{figure}[!t]
  \centering
  \includegraphics[width=0.92\linewidth]{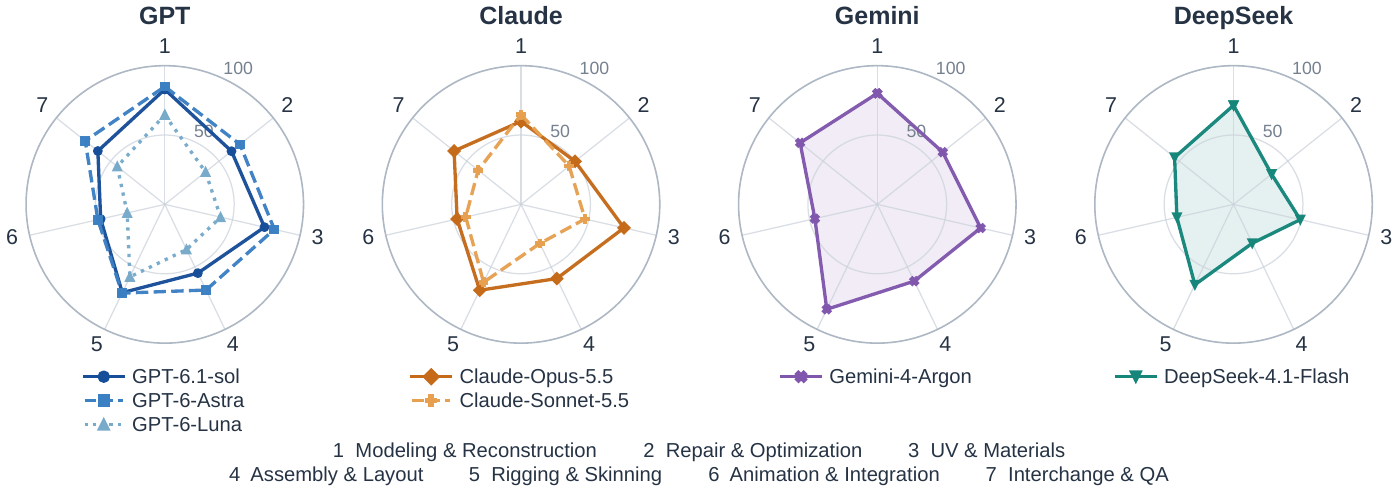}\\[3pt]
  \includegraphics[width=0.92\linewidth]{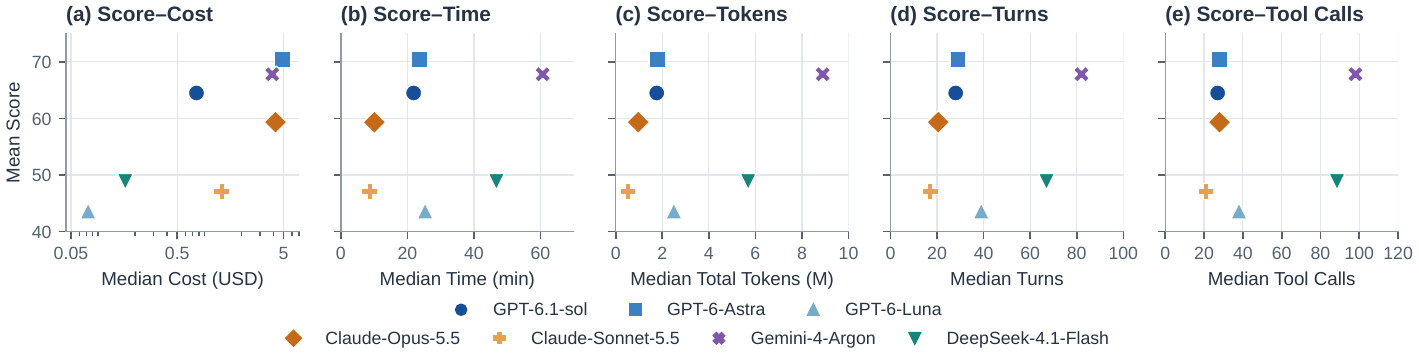}
  \caption{\textbf{Domain capability profiles and resource efficiency across 202 Tasks.}
  \textbf{(Top)} Capability profiles across the 7 Domains grouped by model family; each axis averages constituent Track means equally on a 0--100 scale.
  \textbf{(Bottom)} Mean Task score versus per-Task medians of estimated API cost (log scale, official list pricing with caching~\cite{openai2026pricing,anthropic2026pricing,deepseek2026pricing,google2026pricing}), execution wall time, total tokens, model turns, and top-level tool calls. Neither raw compute nor token volume reproduces the quality ranking.}
  \label{fig:capabilities_and_resources}
\end{figure}

Table~\ref{tab:experiment_overall} reports headline Micro and Track-macro performance alongside each model's effective scored denominator, while Figure~\ref{fig:capabilities_and_resources} pairs Domain capability profiles with multi-axis resource trade-offs. Both aggregation metrics induce the exact same ranking: \textbf{GPT-6 Astra} leads overall (70.7 Micro / 71.2 Track-macro), followed by \textbf{Gemini 4 Argon} (67.8 / 68.5) and \textbf{GPT-6.1 Sol} (65.2 / 65.6), ahead of \textbf{Claude Opus 5.5} (58.0 / 59.0) and a second tier of \textbf{DeepSeek 4.1 Flash} (49.5 / 50.7), \textbf{Claude Sonnet 5.5} (48.0 / 49.1), and \textbf{GPT-6 Luna} (43.5 / 45.4).

\begin{table}[!htbp]
  \centering
  \small
  \setlength{\tabcolsep}{10pt}
  \caption{\textbf{Overall benchmark scores across 202 Tasks.}
  \emph{Scored} gives each model's effective denominator after excluding unscored cells (18 across 1,414 runs; Section~\ref{sec:protocol}). Micro averages all scored Tasks equally (including zeros); Track-macro weights all 20 Track means equally (0--100 scale).}
  \label{tab:experiment_overall}
  \begin{tabular}{@{}lcrr@{}}
    \toprule
    Model & Scored & Micro $\uparrow$ & Track-macro $\uparrow$ \\
    \midrule
    GPT-6 Astra        & 200 / 202 & \textbf{70.7} & \textbf{71.2} \\
    Gemini 4 Argon     & 201 / 202 & 67.8 & 68.5 \\
    GPT-6.1 Sol        & 201 / 202 & 65.2 & 65.6 \\
    Claude Opus 5.5    & 200 / 202 & 58.0 & 59.0 \\
    DeepSeek 4.1 Flash & 197 / 202 & 49.5 & 50.7 \\
    Claude Sonnet 5.5  & 200 / 202 & 48.0 & 49.1 \\
    GPT-6 Luna         & 197 / 202 & 43.5 & 45.4 \\
    \bottomrule
  \end{tabular}
\end{table}

Aggregate scores conceal sharp specialization and non-monotonic resource scaling. Within every system, Domain scores diverge widely, no model leads all seven Domains, and \emph{Animation \& Motion Integration} (D6) stays below 50 for all seven models. Likewise, execution time, token volume, turns, and tool calls correlate with one another yet fail to predict score order, while comparable token volumes differ several-fold in API cost---highlighting \textbf{GPT-6.1 Sol} as a strong cost-efficiency point behind Astra and Argon.

\subsection{Fine-Grained 20-Track Breakdown and Complementarity}
\label{sec:track_results}

Table~\ref{tab:track_scores} details performance across all 7 Domains and 20 Tracks, exposing three overarching patterns:

\begin{table}[!htbp]
  \centering
  \footnotesize
  \setlength{\tabcolsep}{4pt}
  \renewcommand{\arraystretch}{1.02}
  \caption{\textbf{Mean scores by Domain and Track (0--100 scale).}
  Track means include numeric zeros; shaded Domain rows average constituent Track means equally (Track-macro). Bold marks the top model per row.}
  \label{tab:track_scores}
  \begin{tabular}{@{}llrrrrrrrr@{}}
    \toprule
    ID & Domain / Track & Tasks & Astra & Argon & Sol & Opus & DeepSeek & Sonnet & Luna \\
    \midrule
    \rowcolor{trRowTint}
    \textbf{D1} & \textbf{3D Modeling \& Reconstruction} & \textbf{42} & \textbf{84.9} & 80.1 & 82.9 & 59.8 & 71.4 & 64.7 & 64.5 \\
    T1.1 & Brief-Driven Asset Modeling & 11 & 75.4 & 76.4 & \textbf{77.2} & 43.1 & 68.1 & 72.6 & 58.9 \\
    T1.2 & Single-View 3D Reconstruction & 12 & 88.7 & \textbf{90.1} & 80.8 & 49.5 & 60.8 & 42.6 & 51.2 \\
    T1.3 & Multi-View 3D Reconstruction & 11 & \textbf{85.1} & 73.2 & 83.7 & 69.4 & 71.9 & 67.3 & 59.2 \\
    T1.4 & Instruction-Driven Shape Editing & 8 & \textbf{90.5} & 80.5 & 89.9 & 77.4 & 84.9 & 76.1 & 88.5 \\
    \addlinespace[2pt]
    \rowcolor{trRowTint}
    \textbf{D2} & \textbf{Mesh Repair \& Optimization} & \textbf{38} & \textbf{69.3} & 60.3 & 61.5 & 49.8 & 35.0 & 44.3 & 37.5 \\
    T2.1 & 3D Scan Cleanup \& Restoration & 10 & 55.4 & 29.7 & \textbf{64.0} & 49.1 & 35.7 & 48.6 & 50.8 \\
    T2.2 & Topological Integrity Repair & 10 & \textbf{78.3} & 77.0 & 56.2 & 33.4 & 24.5 & 35.7 & 25.6 \\
    T2.3 & Topology-Preserving Surface Repair & 10 & \textbf{72.8} & 62.8 & 54.9 & 37.2 & 11.6 & 25.6 & 9.3 \\
    T2.4 & Retopology \& LOD Optimization & 8 & 70.7 & 71.7 & 70.9 & \textbf{79.5} & 68.3 & 67.5 & 64.4 \\
    \addlinespace[2pt]
    \rowcolor{trRowTint}
    \textbf{D3} & \textbf{Surface, UV \& LookDev} & \textbf{20} & \textbf{81.0} & 76.4 & 73.7 & 76.1 & 49.4 & 47.3 & 41.2 \\
    T3.1 & UV Unwrapping \& Atlas Packing & 11 & 85.9 & 85.9 & \textbf{87.7} & 80.0 & 23.2 & 31.8 & 21.8 \\
    T3.2 & PBR Material \& Surface Shading & 9 & \textbf{76.1} & 66.9 & 59.6 & 72.2 & 75.5 & 62.7 & 60.7 \\
    \addlinespace[2pt]
    \rowcolor{trRowTint}
    \textbf{D4} & \textbf{Spatial Assembly \& Layout} & \textbf{19} & \textbf{68.5} & 61.4 & 55.0 & 59.3 & 31.1 & 31.2 & 36.1 \\
    T4.1 & Part-to-Whole Rigid Assembly & 11 & \textbf{46.4} & 33.7 & 39.4 & 25.6 & 5.6 & 3.2 & 0.6 \\
    T4.2 & Relational Scene Layout Editing & 8 & 90.6 & 89.0 & 70.5 & \textbf{93.1} & 56.5 & 59.3 & 71.6 \\
    \addlinespace[2pt]
    \rowcolor{trRowTint}
    \textbf{D5} & \textbf{Character Rigging \& Skinning} & \textbf{30} & 71.0 & \textbf{83.9} & 70.6 & 68.7 & 64.2 & 62.2 & 58.0 \\
    T5.1 & Skeleton Articulation \& Fitting & 10 & 72.7 & \textbf{82.0} & 69.9 & 73.4 & 64.9 & 66.7 & 63.4 \\
    T5.2 & Skinning \& Weight Binding & 10 & 77.2 & \textbf{89.0} & 77.3 & 66.5 & 64.5 & 64.1 & 52.0 \\
    T5.3 & End-to-End Deformable Rigging & 10 & 63.0 & \textbf{80.7} & 64.6 & 66.1 & 63.3 & 55.9 & 58.6 \\
    \addlinespace[2pt]
    \rowcolor{trRowTint}
    \textbf{D6} & \textbf{Animation \& Motion Integration} & \textbf{32} & \textbf{49.5} & 46.1 & 47.4 & 47.2 & 41.9 & 40.9 & 27.8 \\
    T6.1 & Cross-Skeleton Motion Retargeting & 12 & 32.2 & 15.1 & 31.1 & 30.4 & 23.9 & \textbf{34.3} & 11.4 \\
    T6.2 & Motion Sequence Repair \& Transfer & 10 & 50.6 & \textbf{51.1} & 46.4 & 46.2 & 34.9 & 33.9 & 18.7 \\
    T6.3 & Playable Character \& Socket Integration & 10 & 65.6 & \textbf{72.2} & 64.7 & 65.0 & 66.9 & 54.4 & 53.4 \\
    \addlinespace[2pt]
    \rowcolor{trRowTint}
    \textbf{D7} & \textbf{Pipeline Standardization \& QA} & \textbf{21} & \textbf{73.4} & 71.2 & 61.7 & 61.7 & 54.3 & 39.5 & 43.8 \\
    T7.1 & Asset Standardization \& Exchange & 11 & \textbf{87.3} & 82.7 & 79.1 & 76.4 & 80.9 & 54.1 & 61.4 \\
    T7.2 & Visual \& Deformation QA Diagnosis & 10 & 59.5 & \textbf{59.6} & 44.3 & 47.1 & 27.8 & 25.0 & 26.3 \\
    \bottomrule
  \end{tabular}
\end{table}

\begin{itemize}
  \item \textbf{Explicit contracts are broadly tractable, yet strict handoff checks still separate models:} Every system exceeds 76 on instruction-driven shape editing (T1.4: 76.1--90.5) and stays within a 19-point spread on LOD optimization (T2.4) and playable-character integration (T6.3). Even in strong Tracks such as relational layout (T4.2, peak 93.1), 42/56 submissions complete requested placements while only 24 satisfy every validity constraint. Meanwhile, spreads exceed \textbf{50 points} on topological repair (T2.2), surface repair (T2.3), and UV unwrapping/packing (T3.1)---persisting even on fully delivered tasks (e.g., top four vs.\ bottom three differ by 42.1 points on the five UV tasks where all models deliver).
  \item \textbf{Implicit correspondence creates industry-wide ceilings:} Performance collapses across all systems on \emph{rigid-part assembly} (T4.1: peak 46.4; median 13.8 across 55 delivered assemblies, including 24 delivered zeros, alongside 22 no-output timeouts), \emph{cross-skeleton retargeting} (T6.1: peak 34.3 despite 84/84 deliveries, as joint-position or local-rotation fidelity depresses multiplicative scoring in 77 runs), and \emph{deformation QA diagnosis} (T7.2: peak 59.6 due to missed secondary defects away from the primary posed joint).
  \item \textbf{Stage specialization enables multi-model routing headroom:} Astra leads 7 Tracks (modeling, repair, shading, assembly, exchange), Argon matches 7 Track leads while sweeping all three rigging Tracks (D5: 83.9 vs.\ Astra's 71.0), Sol leads 3 Tracks at lower API cost, Opus leads layout (93.1) and LODs (79.5), and Sonnet leads retargeting (34.3). In a retrospective leave-one-out Domain-routing check across the 192 all-model scored Tasks (routing between Astra and Argon), Track-macro rises from \textbf{71.5} (Astra alone) to \textbf{73.2}, demonstrating concrete headroom for stage-specialized pipelines.
\end{itemize}

\begin{takeawaybox}[Takeaways: Main Benchmark Results]
Overall rankings (Astra 70.7 $>$ Argon 67.8 $>$ Sol 65.2) mask substantial stage-level specialization: Argon dominates rigging (+12.9 over Astra), Opus leads layout and LODs, and Domain-level routing beats any single model. Rigid-part assembly and cross-skeleton retargeting remain unsolved across all frontier systems, and raw compute or token volume does not predict quality.
\end{takeawaybox}

\section{Agent Trajectories, Tool Use, and Interface Ablations}
\label{sec:trajectories}

To understand \emph{how} frontier agents solve (or fail) 3D production handoffs inside Blender, we audit all 1,414 solver trajectories and pair these observations with controlled ablations on visual feedback and Blender MCP.

\subsection{Headless Execution and Inspection-to-Revision Dynamics}
\label{sec:tool_use}
\label{sec:inspection_revision}

Across all 1,414 runs, agents execute \textbf{77,872 top-level tool calls} with a \textbf{97.0\%} success rate (71,901 / 74,121 evaluable calls; Table~\ref{tab:tool_calls}). Three categories account for 95.3\% of calls---direct shell execution (47.1\%), batched multi-tool wrappers (28.5\%), and visual inspection (19.7\%; full breakdown in Appendix Table~\ref{tab:tool_categories})---as agents overwhelmingly drive Blender headlessly via \code{blender --background} Python (1,309/1,414 runs, 92.6\%; optional MCP returns appear in only two Sol runs). Crucially, call reliability does not predict production quality: \textbf{GPT-6 Luna} posts the highest call success rate (98.3\%) yet finishes last overall (43.5 Micro).

\begin{table}[!htbp]
  \centering
  \footnotesize
  \setlength{\tabcolsep}{3.5pt}
  \begin{minipage}[t]{0.47\linewidth}
    \centering
    \caption{\textbf{Tool volume and reliability across 1,414 runs.} Medians are per Task.}
    \label{tab:tool_calls}
    \begin{tabular}{@{}lrrrr@{}}
      \toprule
      Model & Med. & Total & Eval. & Succ.\ (\%) \\
      \midrule
      Astra    & 28.0 &  6,249 &  6,247 & 97.1\% \\
      Argon    & 98.0 & 20,020 & 18,499 & 96.5\% \\
      Sol      & 28.0 &  6,476 &  6,455 & 97.0\% \\
      Opus     & 29.0 &  9,041 &  8,757 & 96.4\% \\
      DeepSeek & 93.0 & 20,462 & 18,713 & 97.3\% \\
      Sonnet   & 22.5 &  6,093 &  5,927 & 96.5\% \\
      Luna     & 38.0 &  9,531 &  9,523 & 98.3\% \\
      \midrule
      \textbf{All} & \textbf{40.0} & \textbf{77,872} & \textbf{74,121} & \textbf{97.0\%} \\
      \bottomrule
    \end{tabular}
  \end{minipage}\hfill
  \begin{minipage}[t]{0.50\linewidth}
    \centering
    \caption{\textbf{Trajectory dynamics by outcome.} Final two columns aggregate second-half steps.}
    \label{tab:trajectory_behavior}
    \begin{tabular}{@{}lrrrr@{}}
      \toprule
      Outcome (Runs) & \shortstack{Renders /\\img.\ ret.} & \shortstack{Reopen\\(num.\ chk.)} & \shortstack{Chk.,\\no edit} & \shortstack{Edit /\\write} \\
      \midrule
      Score $\geq 90$ (219)   & $4\,/\,8$     & 81 (46) & 35.2\% & 13.8\% \\
      Deliv.\ zero (59)       & $1\,/\,16$    & 18 (11) & 43.1\% &  5.8\% \\
      No-out.\ TO (64)        & $16\,/\,28.5$ &  0 (0)  & 41.2\% &  2.0\% \\
      \bottomrule
    \end{tabular}
    \vspace{4pt}
    \parbox{\linewidth}{\scriptsize Across all runs, agents log programmatic \code{stdout} diagnostics in 86.1\% (1,217), save offscreen renders in 68.3\% (966), inspect self-renders in 47.0\% (664), and execute full save--reopen--rewrite cycles in 8.6\% (122).}
  \end{minipage}
\end{table}

\begin{figure}[!htbp]
  \centering
  \includegraphics[width=0.94\linewidth]{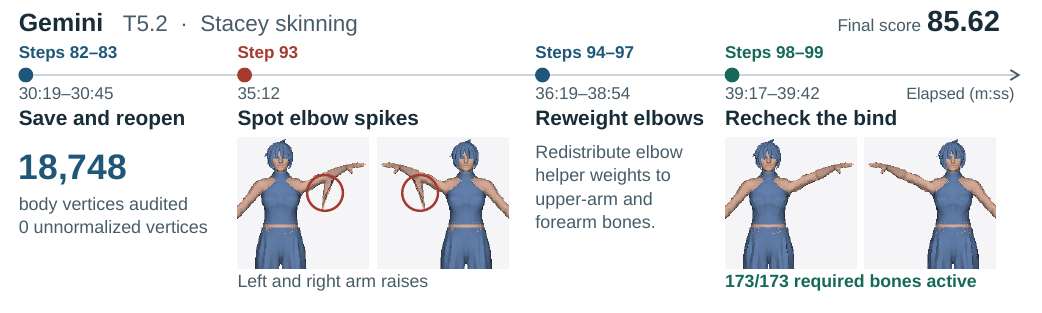}
  \caption{\textbf{Closed-loop programmatic + visual revision (Gemini 4 Argon on T5.2, Stacey).}
  Reopening the saved rig verifies numerical normalization (steps~82--83), arm-raise renders expose elbow spikes (step~93), targeted weight redistribution fixes them (steps~94--97), and final bone checks confirm 173/173 active deform bones (steps~98--99, score 85.62).}
  \label{fig:trajectory_timeline}
\end{figure}

Stratifying trajectories by outcome isolates the behavioral divider between strong deliverables and failures (Table~\ref{tab:trajectory_behavior}). High-scoring runs (\textbf{Score $\geq 90$}) convert early exploration into late-stage construction and cold file verification: edit/output-write share rises from \textbf{5.4\% to 13.8\%} in the second half of steps, 81/219 reopen a saved deliverable (46 with numeric checks), and 124/219 inspect self-renders. Conversely, \textbf{no-output timeouts} generate the highest median renders and image returns (16 / 28.5) while dropping edit/write share to \textbf{2.0\%} (median 0\%) and never reopening a saved file (0/64). Figure~\ref{fig:trajectory_timeline} illustrates this closed-loop pattern on Stacey (T5.2): programmatic checks confirm weight normalization across 18,748 vertices, while pose renders immediately catch elbow spikes that Argon repairs before verifying all 173 required deform bones (score \textbf{85.62}). Even within Argon alone, this dynamic flips across Domains: rigging averages a 26.6\% second-half edit/write share (30/30 outputs) versus 2.3\% in rigid assembly (4/11 outputs).

\subsection{Controlled Ablations: Visual Feedback and Blender MCP}
\label{sec:ablations}

Because main-benchmark solvers rarely invoked optional MCP, we run two controlled $2 \times 2$ ablations fixing \textbf{GPT-6.1 Sol} (high reasoning) across \textbf{MCP requirement} (No MCP vs.\ MCP required via \code{mcp-for-blender} v2.2.6) and \textbf{solver vision} (Disabled vs.\ Enabled). Importantly, the MCP-required arm is a \textbf{coupled tool-and-instruction intervention}---simultaneously exposing live MCP tools and instructing the solver to query via \code{mcp\_\_blender\_\_get\_scene\_info} and edit/export via \code{mcp\_\_blender\_\_execute\_blender\_code} (with CLI retained)---so its effects reflect this combined workflow shift rather than pure tool availability. When vision is disabled, the gateway strips image blocks and disables MCP visual capture.

Crucially, the two ablation suites answer \textbf{distinct questions}:
\begin{itemize}
  \item \textbf{20-Task multi-run suite (overall visual access):} Sampling one Task per Track includes at least four Tasks from reference-image-mandatory Tracks (T1.2, T1.3, T6.2, T7.2), so disabling vision strips required task inputs alongside self-renders. Enabling overall visual access lifts scores sharply ($+10.11$ without MCP; $+11.47$ with MCP; Table~\ref{tab:ablation_20}).
  \item \textbf{154-Task paired suite (intermediate visual feedback):} Excluding all 48 reference-mandatory Tasks (all of T1.2, T1.3, T6.2, T7.2, plus 5 Tasks in T2.3; 616 runs) isolates the effect of enabling intermediate visual observations on Tasks that do not require reference images (Tables~\ref{tab:ablation_154} and~\ref{tab:ablation_domains}). Requiring MCP shifts execution off CLI scripts (median Blender CLI Python calls drop from 6/8 to 0).
\end{itemize}

\begin{table}[!htbp]
  \centering
  \footnotesize
  \setlength{\tabcolsep}{3.2pt}
  \begin{minipage}[t]{0.47\linewidth}
    \centering
    \caption{\textbf{20-Task ablation} (overall visual access; 1 Task/Track $\times$ 3 runs, Sol high).}
    \label{tab:ablation_20}
    \begin{tabular}{@{}lrrrr@{}}
      \toprule
      Metric & \shortstack{No MCP\\No vis.} & \shortstack{MCP req.\\No vis.} & \shortstack{No MCP\\Vision} & \shortstack{MCP req.\\Vision} \\
      \midrule
      Mean score & 53.77 & 53.46 & 63.88 & \textbf{64.93} \\
      Tokens (M) &  2.18 &  1.17 &  1.85 &  2.05 \\
      Turns      &  23.9 &  22.1 &  30.0 &  30.3 \\
      Tool calls &  24.9 &  21.7 &  32.1 &  31.9 \\
      Time (min) &  16.2 &  11.8 &  20.8 &  22.2 \\
      \bottomrule
    \end{tabular}
  \end{minipage}\hfill
  \begin{minipage}[t]{0.50\linewidth}
    \centering
    \caption{\textbf{154-Task paired ablation} (intermediate visual feedback; 16 Tracks, 616 runs).}
    \label{tab:ablation_154}
    \begin{tabular}{@{}lrrrr@{}}
      \toprule
      Metric & \shortstack{No MCP\\No vis.} & \shortstack{MCP req.\\No vis.} & \shortstack{No MCP\\Vision} & \shortstack{MCP req.\\Vision} \\
      \midrule
      Mean score     & 60.06 & 61.52 & \textbf{62.71} & 61.88 \\
      Zero / TO      & 9 / 0 & 8 / 0 & 8 / 0 & 8 / 0 \\
      Med.\ time (m) &  8.65 &  7.68 & 12.26 & 12.57 \\
      Med.\ turns    &  16.0 &  15.0 &  19.0 &  16.0 \\
      Med.\ calls/tok& 19 / 1.07 & 18 / 0.98 & 25 / 1.32 & 24 / 1.41 \\
      \bottomrule
    \end{tabular}
  \end{minipage}
\end{table}

Across all 154 non-reference-mandatory Tasks, enabling intermediate visual feedback yields modest overall shifts whose 95\% paired bootstrap CIs span zero: \textbf{$+2.65$ points} without MCP (95\% CI $[-1.59, +7.02]$, 66 higher / 60 lower / 28 tied) and \textbf{$+0.36$ points} with MCP (95\% CI $[-3.13, +3.92]$, 64 / 56 / 34). At the same time, enabling intermediate visual feedback substantially increases solver overhead across both tooling regimes, raising median wall time by \textbf{41.7\%--63.7\%} (8.65 $\to$ 12.26\,min without MCP; 7.68 $\to$ 12.57\,min with MCP) and median tokens by \textbf{23.4\%--43.9\%} (1.07M $\to$ 1.32M; 0.98M $\to$ 1.41M; Table~\ref{tab:ablation_154}). The coupled MCP intervention shifts means by \textbf{$+1.45$ points} without vision (95\% CI $[-1.84, +4.69]$) and \textbf{$-0.83$ points} with vision (95\% CI $[-4.04, +2.25]$; interaction $-2.29$, 95\% CI $[-6.98, +2.19]$). Domain stratification (Table~\ref{tab:ablation_domains}) explains why aggregate effects are muted: intermediate vision concentrates its gains in appearance-critical \emph{Surface, UV \& LookDev} (\textbf{D3: $+10.76$} without MCP; $+8.09$ with MCP) and \emph{Mesh Repair} (\textbf{D2: $+5.13$}), whereas under vision the MCP intervention improves \emph{Standardization} (\textbf{D7: $+6.36$}) while trailing CLI+vision in \emph{Mesh Repair} ($-4.73$) and \emph{Rigging} ($-4.52$). Paired trajectory inspections (Appendix~\ref{app:ablation_mechanisms}) confirm that \textbf{contract-aligned verification matters more than transport}: visual previews catch shading and local surface defects, yet neither vision nor MCP prevents zero scores when a solver omits a hidden programmatic invariant such as \code{use\_deform} filtering or exact pivot bounds.

\begin{table}[!htbp]
  \centering
  \footnotesize
  \setlength{\tabcolsep}{6pt}
  \caption{\textbf{Extended 154-Task paired ablation by Domain} (equal weight per included Task).}
  \label{tab:ablation_domains}
  \begin{tabular}{@{}llrrrrr@{}}
    \toprule
    Domain & Included Tracks & Tasks
      & \shortstack{No MCP\\No vis.} & \shortstack{MCP req.\\No vis.} & \shortstack{No MCP\\Vision} & \shortstack{MCP req.\\Vision} \\
    \midrule
    D1 Modeling & T1.1, T1.4 & 19 & 72.63 & 70.46 & 71.39 & \textbf{74.39} \\
    D2 Repair   & T2.1--T2.4 & 33 & 57.11 & 57.18 & \textbf{62.24} & 57.50 \\
    D3 LookDev  & T3.1--T3.2 & 20 & 65.69 & 68.65 & 76.45 & \textbf{76.74} \\
    D4 Assembly & T4.1--T4.2 & 19 & 43.50 & 42.31 & 41.09 & \textbf{43.65} \\
    D5 Rigging  & T5.1--T5.3 & 30 & 65.67 & \textbf{71.18} & 69.60 & 65.08 \\
    D6 Motion   & T6.1, T6.3 & 22 & 45.66 & \textbf{49.34} & 47.28 & 46.46 \\
    D7 Pipeline & T7.1       & 11 & 79.09 & 77.27 & 73.64 & \textbf{80.00} \\
    \midrule
    \textbf{All} & \textbf{16 Tracks} & \textbf{154} & 60.06 & 61.52 & \textbf{62.71} & 61.88 \\
    \bottomrule
  \end{tabular}
\end{table}

\begin{takeawaybox}[Takeaways: Trajectories and Interface Ablations]
Tool-call reliability (97.0\%) is necessary but insufficient: strong runs turn inspection into late-stage edits and file-reopen checks, whereas timeouts stall in passive render loops. Separating overall visual access (20-Task suite) from intermediate visual feedback (154 non-reference-mandatory Tasks) reveals modest aggregate gains ($+2.65$ / $+0.36$; 95\% CIs spanning zero) alongside a 41.7\%--63.7\% increase in median wall time and a 23.4\%--43.9\% increase in median tokens, with positive gains concentrated in LookDev ($+10.76$ in D3); meanwhile, the coupled Blender MCP intervention aids delivery only when paired with contract-aligned checks.
\end{takeawaybox}

\section{Diagnostic Failure Analysis and Design Implications}
\label{sec:analysis}

\subsection{Why Performance Varies Across Operations}
\label{sec:why_varies}

Across \ba{}, frontier agents succeed reliably whenever a brief decomposes into explicit state edits paired with actionable intermediate probes---exemplified by shape editing (T1.4: 76.1--90.5, where wall thickness, hinge clearance, and self-intersections are checked iteratively), relational scene layout (T4.2: objects and spatial relations are named explicitly), and character rigging (D5: target bone names and public test poses expose deformation errors directly). Conversely, every system struggles when it must first infer \emph{implicit geometric or skeletal correspondences} and then satisfy coupled global constraints simultaneously: in rigid-part assembly (T4.1), anonymous parts must be identified and mated using only rigid transforms where one local placement breaks downstream interfaces; in cross-skeleton retargeting (T6.1), differing rest poses, local axes, and proportions mean a locally plausible joint rotation displaces entire downstream limbs across the clip.

\subsection{Taxonomy of Zero-Score Failures: Two Opposite Stopping Errors}
\label{sec:zero_taxonomy}

Across all 1,414 runs, \textbf{135 cells (9.5\%)} score zero: \textbf{76 without an archived deliverable} (64 two-hour timeouts, 9 unrecovered runtime errors, and 3 silent no-output exits) and \textbf{59 delivered zeros} (51 stopping within 30 minutes and 29 explicitly asserting completion). Tables~\ref{tab:timeouts_by_model}--\ref{tab:failure_modes} expose two opposite stopping errors.

\begin{table}[!htbp]
  \centering
  \footnotesize
  \setlength{\tabcolsep}{3pt}
  \begin{minipage}[t]{0.44\linewidth}
    \centering
    \caption{\textbf{Zeros and timeouts by model} (ordered by timeout count; 47 of 111 timeouts still leave a file on disk).}
    \label{tab:timeouts_by_model}
    \begin{tabular}{@{}lrrrr@{}}
      \toprule
      Model & Zeros & TOs & No art. & Deliv.\ 0 \\
      \midrule
      Sol      & 11 &  1 &  2 &  9 \\
      Sonnet   & 16 &  1 &  1 & 15 \\
      Astra    &  9 &  5 &  4 &  5 \\
      Luna     & 27 &  9 & 10 & 17 \\
      Opus     & 21 & 20 & 18 &  3 \\
      Argon    & 22 & 34 & 20 &  2 \\
      DeepSeek & 29 & 41 & 21 &  8 \\
      \midrule
      \textbf{Total} & \textbf{135} & \textbf{111} & \textbf{76} & \textbf{59} \\
      \bottomrule
    \end{tabular}
  \end{minipage}\hfill
  \begin{minipage}[t]{0.53\linewidth}
    \centering
    \caption{\textbf{Diagnostic triggers of all 59 delivered zeros.}}
    \label{tab:archived_zero_reasons}
    \begin{tabular}{@{}lr@{}}
      \toprule
      Triggering criterion (Evaluator finding) & Pairs \\
      \midrule
      General validity and preservation gates (6 skinning; 3 mesh/ID) & 9 \\
      Rigid assembly surface-area preservation gate & 8 \\
      Rigid assembly part proximity ($>2\times$ soft tol.) & 16 \\
      Pose \& region QA diagnosis (both F1 = 0 after schema) & 11 \\
      Scene validity / bounds / protected appearance & 4 \\
      Submission package (missing file / invalid LOD / dep.) & 4 \\
      Scene goal progress (2); local surface repair (2) & 4 \\
      Other task-specific criteria (material / root / recon.) & 3 \\
      \midrule
      \textbf{Total delivered zeros} & \textbf{59} \\
      \bottomrule
    \end{tabular}
  \end{minipage}
\end{table}

\begin{table}[!htbp]
  \centering
  \footnotesize
  \setlength{\tabcolsep}{5pt}
  \caption{\textbf{Two opposite zero-score stopping errors and the capability deficit each isolates.}}
  \label{tab:failure_modes}
  \begin{tabular}{@{}p{0.17\linewidth}p{0.39\linewidth}p{0.39\linewidth}@{}}
    \toprule
    Dimension & \textbf{Analysis without commitment} (64 no-output TOs) & \textbf{Commitment without verification} (59 delivered zeros) \\
    \midrule
    Empirical signature & 61/64 never write to \code{output/}; 99 vs.\ 35 med.\ steps ($\geq 90$) & 51/59 stop within 30\,min; 29/59 claim completion \\
    Deficit isolated & Progress estimation against a finite horizon & Self-verification against explicit handoff contracts \\
    Predicted remedy & Remaining-budget readouts; forced early scaffolding & Mandatory cold-reopen acceptance checks \\
    \bottomrule
  \end{tabular}
\end{table}

\paragraph{Analysis without commitment (64 no-output timeouts).}
In 61 of 64 no-output timeouts, the solver never once writes to \code{output/}, spending a median of 99 steps in read--compare loops (concentrated in Argon 20, DeepSeek 21, and Opus 15, versus zero for Sol and Sonnet). Table~\ref{tab:domain_execution} shows that three Domains---\emph{Mesh Repair} (D2), \emph{Surface \& UV} (D3), and \emph{Spatial Assembly} (D4)---comprise only 38.1\% of Tasks yet absorb \textbf{78.4\% of all timeouts (87/111)} and \textbf{89.1\% of no-output timeouts (57/64)}, with all 27 D4 timeouts occurring in rigid assembly (T4.1) and zero in rigging (D5). Across two five-part ear-cup assembly variants, \emph{Rigid Assembly-6} (with reference views) reaches \textbf{95.58}, whereas \emph{Rigid Assembly-5}---which simultaneously changes initial part transforms and omits reference views---yields \textbf{0} across all seven models (3 timeouts, 4 zero-scoring deliveries); because both transforms and reference views vary together, this contrast reflects how spatial ambiguity compounds search difficulty rather than an isolated reference-view ablation.

\begin{table}[!htbp]
  \centering
  \footnotesize
  \setlength{\tabcolsep}{4pt}
  \caption{\textbf{Solver timeouts (all 7 models) and paired Argon--Astra comparison by Domain.}
  Time ratios report medians of Task-wise Argon-to-Astra wall-time ratios; Micro scores average paired scored Tasks (199 total), including zeros.}
  \label{tab:domain_execution}
  \begin{tabular}{@{}lrrrrrrrr@{}}
    \toprule
    & \multicolumn{3}{c}{Timeouts (1,414 runs)} & \multicolumn{5}{c}{Paired Argon--Astra comparison} \\
    \cmidrule(lr){2-4}\cmidrule(l){5-9}
    Domain & Runs & Timeouts & No out. & Timed & Pairs & Time ratio & Argon & Astra \\
    \midrule
    D1 Modeling \& Recon.\ & 294 & 21 (7.1\%)  &  6 & 42 & 39 & $2.01\times$ & 80.31 & \textbf{85.01} \\
    D2 Mesh Repair         & 266 & 39 (14.7\%) & 21 & 38 & 38 & $2.41\times$ & 59.73 & \textbf{69.24} \\
    D3 Surface \& LookDev  & 140 & 21 (15.0\%) & 14 & 20 & 20 & $2.21\times$ & 77.36 & \textbf{81.47} \\
    D4 Assembly \& Layout  & 133 & 27 (20.3\%) & 22 & 19 & 19 & $2.28\times$ & 57.02 & \textbf{65.00} \\
    D5 Rigging \& Skinning & 210 &  0 (0.0\%)  &  0 & 30 & 30 & $3.11\times$ & \textbf{83.90} & 70.98 \\
    D6 Animation \& Motion & 224 &  3 (1.3\%)  &  1 & 32 & 32 & $2.17\times$ & 44.19 & \textbf{48.38} \\
    D7 Pipeline \& QA      & 147 &  0 (0.0\%)  &  0 & 21 & 21 & $2.56\times$ & 71.71 & \textbf{74.06} \\
    \bottomrule
  \end{tabular}
\end{table}

\begin{figure}[!t]
  \centering
  \includegraphics[width=0.80\linewidth]{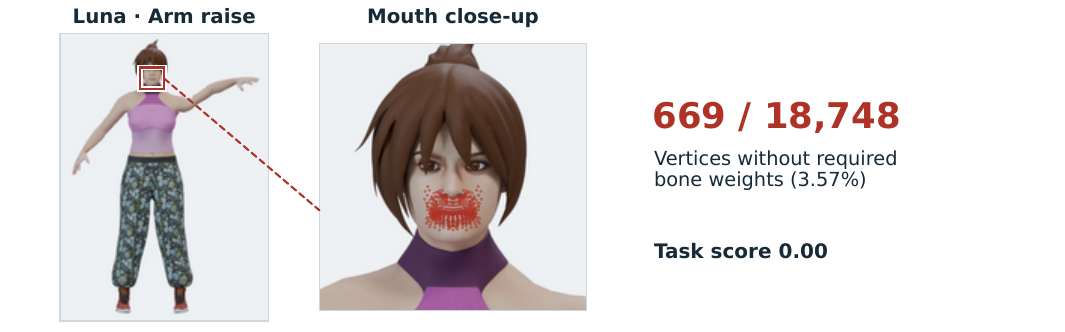}\\[-1pt]
  {\footnotesize\sffamily\textbf{(a)} Skinning \& Weight Binding-7 (Stacey, Luna): 669/18,748 vertices bound only to facial deformers outside the 173 required bones.}\\[3pt]
  \includegraphics[width=0.80\linewidth]{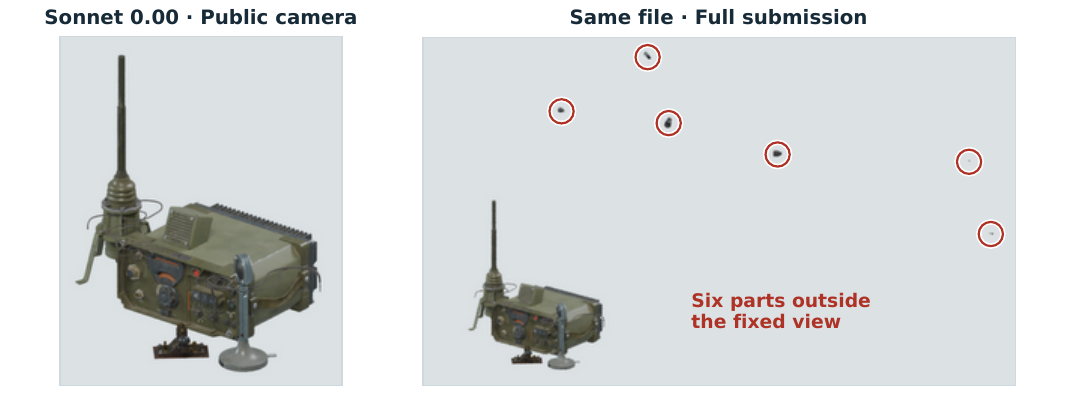}\\[-1pt]
  {\footnotesize\sffamily\textbf{(b)} Rigid Assembly-8 (Radio, Sonnet): camera-plausible cluster hides six scattered parts outside the frame.}\\[3pt]
  \includegraphics[width=0.80\linewidth]{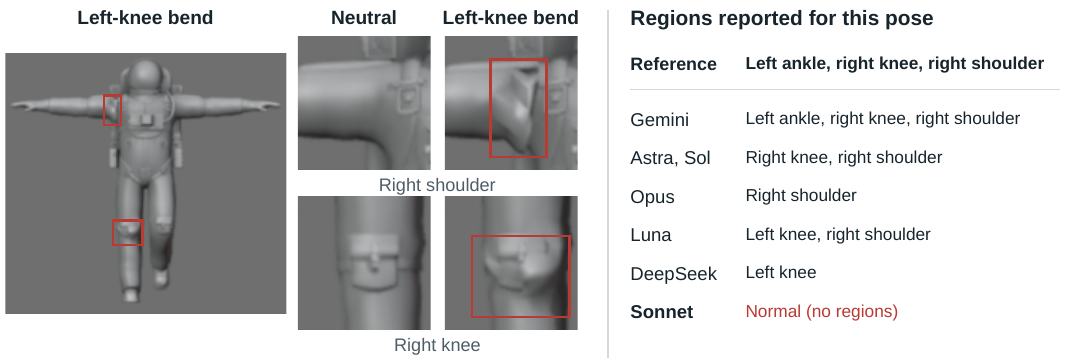}\\[-1pt]
  {\footnotesize\sffamily\textbf{(c)} Visual \& Deformation QA-4 (Astronaut knee bend): missed secondary shoulder, knee-pad, and ankle defects.}
  \caption{\textbf{Three representative commitment-without-verification zero-score deliveries.}
  \textbf{(a)} Luna audits all 179 Blender deform bones and submits at 18.1\,min, missing that 3.57\% of vertices have zero influence on the brief's 173 required bones (hard-gate zero).
  \textbf{(b)} Sonnet preserves surface area yet scores zero because all 14 parts exceed the soft placement tolerance.
  \textbf{(c)} Sonnet inspects only the front view twice and submits a schema-valid ``normal'' report (score 0), whereas Argon compares front/side crops to catch all three regions.}
  \label{fig:failure_archetypes}
\end{figure}

\paragraph{Commitment without verification.}
On the opposite pole, 59 delivered artifacts score zero---led by rigid assembly (24), QA diagnosis (11), and skinning weight gates (6). In T4.1, 55 of 77 runs produce an archived deliverable; of the 27 timeouts, 22 leave no deliverable and five retain a saved artifact on disk. Across all 55 deliveries, continuous part-wise proximity averages \textbf{30.92} (median \textbf{13.84}; mean \textbf{54.85} over the 31 positive-scoring runs) and peaks at \textbf{98.06} (Argon on \emph{Rigid Assembly-2}); the \textbf{24 delivered zeros} split cleanly into \textbf{8} surface-area preservation failures (area ratio outside $[0.999, 1.001]$) and \textbf{16} submissions that preserve surface area yet score zero because every part lies beyond the $2\times$ soft placement tolerance. Figure~\ref{fig:failure_archetypes} illustrates all three dominant zero-score delivery archetypes.

\subsection{Residual Defects Beyond Zeros}
\label{sec:residual_defects}

Beyond outright zeros, \textbf{104 saved deliverables score in $(0, 20]$}, with \textbf{68 clustering in three Tracks}: cross-skeleton retargeting (34), topology-preserving surface repair (20), and UV unwrapping/packing (14). Moreover, 20 Tasks have an all-model best score below 50 (13 in retargeting and assembly) despite 117/140 deliveries and 97.5\% tool-call success. Two recurring failure patterns drive these low scores (detailed visual plates in Appendix~\ref{app:residual_defects}):
\begin{itemize}
  \item \textbf{Preserving surroundings while leaving target defects intact (T3.1, T2.3):} All 14 low-scoring UV runs retain geometry/integrity credit while earning zero on target UV regions (9/14) or fixing only one of five regions (5/14). Similarly, all 20 low-scoring T2.3 runs preserve intact mesh regions above 0.99 while averaging a median local repair score of 0.101; removing six reference views reduces scores on 24 of 29 paired model--character outputs (e.g., Sol drops from 96.04 to 5.22 on the astronaut).
  \item \textbf{Single weak motion components and unrendered temporal spikes (T6.1, T6.2):} Under T6.1's multiplicative motion rubric, an active component drops $\leq 0.50$ in 31 of 34 low-scoring outputs (versus 11/49 scoring $>20$), collapsing scores below 50 across all nine climbing, punching, and scratching variants. In T6.2, sparse keyframe previews hide transient frame-level rotation spikes $\geq 30^\circ$ (e.g., $57.4^\circ$ at frame~5 on an otherwise high-scoring Argon output).
\end{itemize}

\subsection{Feedback Structure, Compute Co-Variation, and Design Implications}
\label{sec:design_implications}

Synthesizing our execution, failure, and ablation analyses reveals a consistent empirical pattern: \textbf{how solver wall-clock time, delivery reliability, and final score co-vary depends sharply on the structure of intermediate feedback}. Where intermediate diagnostics expose a \emph{continuous, directional gradient}---such as weight coverage and pose deformation in rigging (D5)---longer iterative refinement coincides with 100\% delivery and strong gains: Argon outscores Astra by \textbf{12.92 points} (83.90 vs.\ 70.98) at $3.11\times$ median wall time (Table~\ref{tab:domain_execution}; Figure~\ref{fig:trajectory_timeline}). Where acceptance hinges on \emph{discrete, globally coupled predicates}---topological closure (D2), overlap-free UV packing (D3), or multi-part mating consistency (D4)---D2--D4 absorb 87/111 timeouts and Argon spends $2.21\times$--$2.41\times$ Astra's time while trailing in all three Domains (7/19 non-deliveries in D4 vs.\ 1 for Astra). Because Table~\ref{tab:domain_execution} varies model identity alongside wall time, this cross-model contrast is observational (echoed within Argon's own trajectories on Stacey vs.\ radio); testing causal compute-scaling laws directly via fixed-model, fixed-Task budget$\times$feedback sweeps remains an important direction for future work.

\begin{takeawaybox}[Design Implications for Production-Ready 3D Agents]
An aggregate score conflates \emph{admissibility}, \emph{graded quality}, \emph{timely delivery}, and \emph{cost}. Closing the studio-readiness gap requires three orthogonal levers:
\begin{enumerate}
  \item \textbf{Eliminate non-delivery:} Expose remaining wall-clock budget readouts and require early scaffold writes to \code{output/} before long refinement loops.
  \item \textbf{Eliminate silent contract breaches:} Mandate cold file-reopen checks against explicit brief invariants---required deform-bone lists, \code{use\_deform} filters, multi-view pose suites, and reference pivot bounds---rather than stopping on a single favorable render.
  \item \textbf{Solve implicit spatial--temporal correspondence:} Overcoming ceilings in rigid assembly (T4.1) and cross-skeleton retargeting (T6.1) requires stronger 3D geometric registration, kinematic solvers, and dense full-clip verification rather than longer token horizons alone.
\end{enumerate}
\end{takeawaybox}

\section{Conclusion and Future Directions}
\label{sec:conclusion}

We introduced \ba{}, a professional-pipeline benchmark for evaluating 3D agents on end-to-end production handoffs within individual technical-art stages inside Blender. Spanning \textbf{7 Domains}, \textbf{20 Tracks}, and \textbf{202 Tasks} across objects, scenes, and articulated characters, \ba{} pairs Expert-in-the-Loop co-designed production briefs with calibrated, deliverable-centric evaluators that accept diverse construction workflows while strictly enforcing structural, semantic, visual, and downstream usability contracts.

Comprehensive evaluation of seven frontier models across 1,414 runs and 77,872 tool calls reveals sharp operation-level specialization rather than a uniform 3D ranking. Frontier agents already exhibit strong scripting competence on explicit, verifiable modeling, layout, and standardization tasks, yet hit steep ceilings whenever production handoffs demand implicit geometric or skeletal correspondence under coupled constraints---most visibly in rigid-part assembly and cross-skeleton motion retargeting. Trajectory, ablation, and failure analyses further demonstrate that high tool-call reliability masks two opposite stopping failures (\emph{analysis without commitment} versus \emph{commitment without verification}), that the relationship between feedback structure, solver wall time, delivery, and score varies markedly across tasks, and that enabling intermediate visual observations on 154 non-reference-mandatory Tasks yields small positive aggregate point estimates ($+2.65$ without MCP and $+0.36$ with MCP, with both 95\% CIs spanning zero), with the largest observed Domain-level gains in appearance-sensitive stages such as LookDev ($+10.76$).

\paragraph{Future directions.}
While the current release evaluates end-to-end production handoffs within single technical-art stages inside Blender, several natural extensions will further narrow the gap between visual synthesis and production 3D engineering:
\begin{itemize}
  \item \textbf{Multi-DCC and engine workflows:} Extending \ba{} across additional DCC tools and real-time engines (e.g., Maya, Houdini, Unreal Engine, Unity) to capture cross-application round-tripping and runtime validation.
  \item \textbf{Longer-horizon, multi-stage pipelines:} Constructing chained production assignments where agents must hand off assets across modeling, UV/lookdev, rigging, animation, and engine integration while preserving consistency across stages.
  \item \textbf{Controlled compute-by-feedback scaling and broader architectures:} Running fixed-model, fixed-Task factorial sweeps crossing time/token budgets with intermediate feedback design to test causal compute-scaling laws, alongside evaluating open-weight models, specialized 3D foundation models, multi-model routed pipelines, and verification-aware agent harnesses on our public leaderboard.
\end{itemize}

\begin{samepage}
\section{Contributors}
\label{sec:contributors}

\noindent
\textbf{Core Contributors} (equal contribution\textsuperscript{*}): Mingjing Yi\textsuperscript{*}, Yu Zhu\textsuperscript{*}

\vspace{3pt}
\noindent
\textbf{Contributors}: Baolin Liu, Zongyuan Yang\textsuperscript{\dag}, Yuke Lou, Yang Han, Shimu Wang, Zhengdong Guo

\vspace{3pt}
\noindent
{\footnotesize\textsuperscript{\dag}Work completed during an internship at Seele AI prior to September 2026.}
\end{samepage}

\bibliographystyle{unsrtnat}
{\setlength{\bibsep}{2pt plus 0.5pt}\bibliography{main}}

\clearpage
\appendix
\section{Benchmark Details: Calibration, Provenance, Positioning, and Tooling}
\label{app:details}

\subsection{Worked Hybrid-Grading Example: Public Payphone (T2.1)}
\label{app:worked_example}

To make \ba{}'s hybrid grading concrete, we trace GPT-6 Astra's submission on the Public Payphone scan-repair task (Figure~\ref{fig:benchmark_overview}, top-left), where the agent must close scan-induced holes while preserving intentional design openings (handset mount and service cavity):
\begin{itemize}
  \item \textbf{Geometry score (70.41):} The verifier loads the submitted mesh in Blender 5.1.2 against the reference in shared world coordinates without realignment. Four weighted sub-metrics yield 70.4055 (Table~\ref{tab:worked_scan_repair}): \emph{Shape} (surface proximity, silhouette, depth), \emph{Structure} (local geometry, feature/layer preservation, protected-void clearance), \emph{Surface} (normal agreement), and \emph{Integrity} (topology defects and orientation).
  \item \textbf{Visual score (35.00):} Three independent, blinded GPT-6.1 Sol judges (low reasoning) inspect six neutral renders (two global views plus one detail view for candidate and reference), each scoring up to 25 points across four criteria. All three assign $10 + 10 + 10 + 5 = 35$. With three valid judgments, the evaluator takes the median whenever at least one pair agrees within 10 total points and 5 points per criterion (otherwise taking the mean with a disagreement warning; fewer than three valid judgments mark the submission unscored).
  \item \textbf{Final score with major-defect cap (52.70):} Geometry and vision average equally ($0.5 \times 70.4055 + 0.5 \times 35 = 52.7028$). If at least two judges flag the same region and major-defect type, the score is capped at 59; all three flag missing handset-mount pieces, altered service-cavity openings, and lost front-panel detail, yielding \textbf{52.70}. Notably, the 98.20\% Integrity score alone would have missed every design-preservation failure.
\end{itemize}

\begin{table}[!htbp]
  \centering
  \scriptsize
  \setlength{\tabcolsep}{4pt}
  \renewcommand{\arraystretch}{0.96}
  \begin{minipage}[t]{0.43\linewidth}
    \centering
    \caption{\textbf{Worked geometry breakdown} on the Public Payphone scan-repair task (Astra).}
    \label{tab:worked_scan_repair}
    \begin{tabular}{@{}lrr@{}}
      \toprule
      Geometry component & Weight & Score (\%) \\
      \midrule
      Shape     & 20\% & 70.86 \\
      Structure & 30\% & 51.32 \\
      Surface   & 30\% & 70.66 \\
      Integrity & 20\% & 98.20 \\
      \midrule
      \textbf{Weighted Geometry} & 100\% & \textbf{70.41} \\
      \bottomrule
    \end{tabular}
  \end{minipage}\hfill
  \begin{minipage}[t]{0.53\linewidth}
    \centering
    \caption{\textbf{Third-party asset provenance and licenses} across 116 audited external assets (+26 author-created). Sketchfab / Objaverse includes 60 Objaverse assets~\cite{deitke2023objaverse}, counted once.}
    \label{tab:asset_provenance}
    \begin{tabular}{@{}lrrr@{}}
      \toprule
      Source & Total & CC0 1.0 & CC BY 4.0 \\
      \midrule
      Sketchfab / Objaverse & 65 & 0 & 65 \\
      Quaternius & 21 & 21 & 0 \\
      Poly Haven~\cite{polyhaven2026} & 15 & 15 & 0 \\
      BlenderKit & 10 & 10 & 0 \\
      KayKit & 4 & 4 & 0 \\
      Kenney & 1 & 1 & 0 \\
      \midrule
      \textbf{Total third-party} & \textbf{116} & \textbf{51} & \textbf{65} \\
      \bottomrule
    \end{tabular}
  \end{minipage}
\end{table}

\subsection{Asset Provenance and Positioning Among 3D Agent Benchmarks}
\label{app:provenance}
\label{app:positioning}

Table~\ref{tab:asset_provenance} summarizes third-party licensing across all 116 external assets (51 CC0 1.0, 65 CC BY 4.0) alongside 26 author-created assets.

Building on executable-artifact agent benchmarks such as HELM~\cite{liang2022helm}, BIG-bench~\cite{srivastava2022bigbench}, AgentBench~\cite{liu2023agentbench}, OSWorld~\cite{xie2024osworld}, VisualWebArena~\cite{koh2024visualwebarena}, WorkflowArena~\cite{jiang2026workflowarena}, SWE-bench~\cite{jimenez2024swebench}, Benchmarks as Software~\cite{buchanan2026benchmarkssoftware}, and WorldFoundry~\cite{tian2026worldfoundry}, recent 3D agent benchmarks operate directly inside Blender or game engines (Table~\ref{tab:benchmark_comparison}) alongside specialized suites for articulation~\cite{cai2026artisan}, cyclic stability~\cite{zhang2026cyc3d}, parametric CAD~\cite{chen2026parametriccadbench,rodrigues2026done}, 3D verification~\cite{ma2026sciencevisionaiobservereason,li2026threedverifierbench}, and simulation~\cite{bruneau2026martine,chen2026gtagym,pernas2026simulean}. Unlike suites centered on isolated operators or render similarity, \ba{} evaluates complete TA-defined production handoffs where edits, preservation guarantees, and downstream contracts must hold concurrently.

\begin{table}[!htbp]
  \centering
  \scriptsize
  \setlength{\tabcolsep}{5pt}
  \renewcommand{\arraystretch}{0.95}
  \caption{\textbf{Comparison of native 3D agent benchmarks} across scale, focus, and evaluated deliverable.}
  \label{tab:benchmark_comparison}
  \begin{tabular}{@{}llll@{}}
    \toprule
    \textbf{Benchmark} & \textbf{Scale} & \textbf{Task focus} & \textbf{Deliverable} \\
    \midrule
    BlenderWorld~\cite{fang2026blenderworld} & 223 briefs & Reference-driven creation & Editable Blender project \\
    Frontier3DBench~\cite{lin2026frontier3dbench} & 145 tasks & Objects, scenes, interactive worlds & Blender file or Unreal project \\
    Code4Scene~\cite{ye2026code4scene} & 170 cases (v2), 83 public & Scene construction and editing & Unreal Engine scene \\
    BlenderGym~\cite{gu2025blendergym} & 245 scene pairs & Goal-based scene editing & Edited Blender Python script \\
    BlenderFORGE~\cite{guo2026blenderforge} & 800 test tasks & Scene property editing & Edited Blender scene \\
    3DCodeEdit~\cite{wang2026threedcodeedit} & 2,592 edits, 108 programs & Instruction-guided code edits & Revised Blender program \\
    3DHarnessBench~\cite{liu2026threedharnessbench} & 100 target objects & Reconstruction with varied access & Blender reconstruction program \\
    BVB~\cite{tang2026bvb} & 288 scenes (v3) & Video-to-3D reconstruction & Blender program and scene \\
    \midrule
    \rowcolor{trRowTint}
    \textbf{BlenderArena (Ours)} & \textbf{202 Tasks, 20 Tracks} & \textbf{TA production handoffs} & \textbf{Asset package, export, QA report} \\
    \bottomrule
  \end{tabular}
\end{table}

\subsection{Tool Categories and Ablation Task-Level Mechanisms}
\label{app:ablation_mechanisms}

Table~\ref{tab:tool_categories} details all 77,872 solver tool calls across the 1,414 main-benchmark runs. Even among the highest-volume models, tool mixes diverge: Argon allocates 73.4\% of 20,020 calls to shell execution and 19.8\% to visual inspection, whereas DeepSeek allocates 58.4\% of 20,462 calls to shell and 33.4\% to visual inspection.

\begin{table}[!htbp]
  \centering
  \scriptsize
  \setlength{\tabcolsep}{6pt}
  \renewcommand{\arraystretch}{0.96}
  \caption{\textbf{Functional breakdown of all 77,872 top-level solver tool calls} across 1,414 runs.}
  \label{tab:tool_categories}
  \begin{tabular}{@{}lrrl@{}}
    \toprule
    Category & Calls & Share & Primary role in Blender workflows \\
    \midrule
    Shell execution          & 36,673 & 47.1\%  & Run headless Blender/Python scripts and workspace queries \\
    Batched wrapper          & 22,209 & 28.5\%  & Dispatch one or more nested tool actions per turn \\
    Visual inspection        & 15,321 & 19.7\%  & View public references and rendered verification images \\
    Process polling / wait   &  3,374 &  4.3\%  & Poll stdin, monitor, or wait on long-running jobs \\
    File creation / editing  &    239 &  0.31\% & Write, patch, edit, or rename scripts and files \\
    Text file reading        &     29 &  0.04\% & Read non-image files directly \\
    Auxiliary / other        &     27 &  0.03\% & Tool discovery and miscellaneous control calls \\
    \midrule
    \textbf{Total}           & \textbf{77,872} & \textbf{100.0\%} & \\
    \bottomrule
  \end{tabular}
\end{table}

Paired trajectory inspections from the 154-Task ablation illustrate why verification contracts outweigh transport interfaces:
\begin{itemize}
  \item \textbf{Where vision wins (PBR Shading-2, D3):} Close-up renders let vision solvers spot harsh leather speculars and cloth-like microtexture on an armchair, lifting visual surface detail (V2) from 6 to 12 and total score from 42/44 to 49 at equal technical credit (15).
  \item \textbf{Where vision misses a hidden invariant (Skinning-4, Astronaut, D5):} Vision+MCP checks pose previews and bone-name groups yet omits Blender's \code{use\_deform} filter, leaving 576/44,500 vertices without valid deform weights (score 0), whereas no-vision MCP includes the filter (63.63) and no-MCP vision passes coverage while fixing buckle distortion (74.45).
  \item \textbf{Where follow-up renders catch local geometry (Topology Repair-5, D2):} Both vision solvers repair a radio casing symmetrically, but an extra render prompts no-MCP vision to fix displaced knob ribs (100), whereas MCP vision checks global closure while leaving the knob damaged (68.05).
  \item \textbf{Where contract-aligned re-import checks win (Asset Standardization-4, D7):} No-MCP solvers center the control root using the mean of individual caster centers (18.98\,mm offset, score 50), whereas MCP solvers verify overall caster contact bounds matching the evaluator (100).
\end{itemize}

\section{Residual-Defect Diagnostic Case Studies}
\label{app:residual_defects}

\begin{figure}[!htbp]
  \centering
  \includegraphics[width=0.74\linewidth]{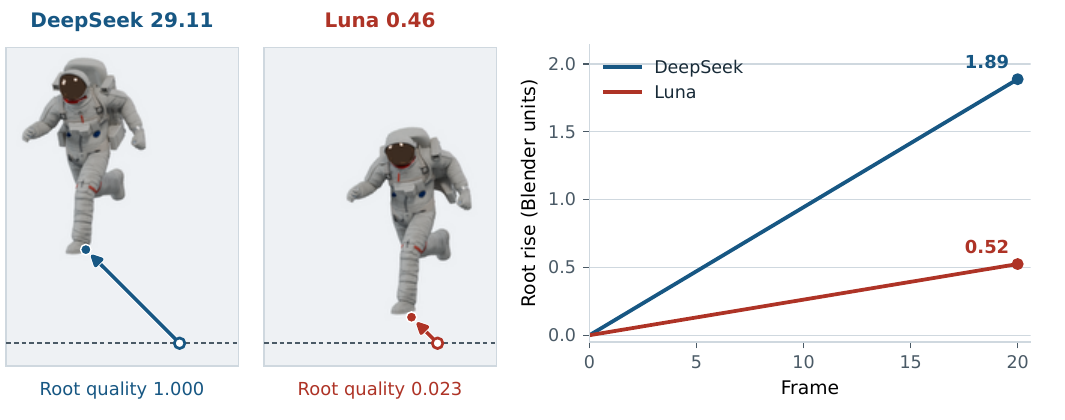}
  \caption{\textbf{Residual-defect diagnostic in cross-skeleton retargeting (T6.1, Astronaut climb).}
  Luna climbs 0.52 units vs.\ DeepSeek's 1.89 by frame~20; under multiplicative scoring, a single weak root-motion term (0.023) collapses total credit to 0.46.}
  \label{fig:app_retargeting_root}
\end{figure}

\begin{figure}[!htbp]
  \centering
  \includegraphics[width=0.74\linewidth]{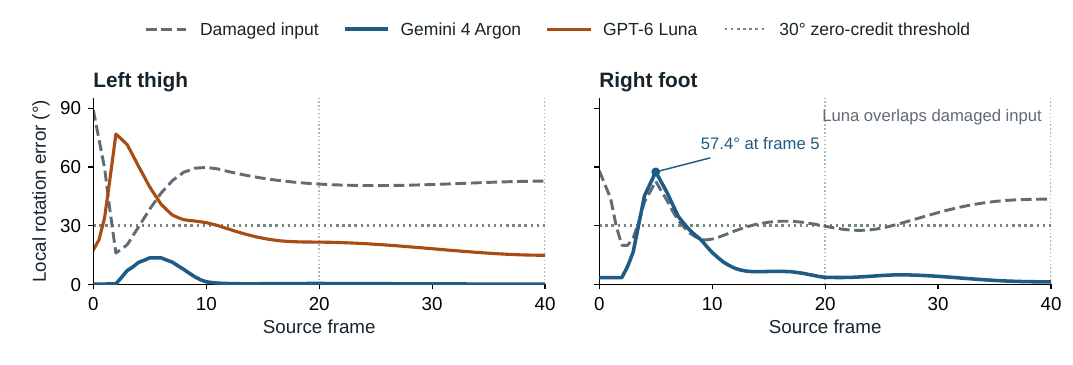}
  \caption{\textbf{Residual-defect diagnostic in motion repair (T6.2, Jump-start, 81 frame samples).}
  Argon's right foot is $<4^\circ$ at rendered frames yet spikes to $57.4^\circ$ at frame~5 (9 early samples $\geq 30^\circ$ receive zero sample credit).}
  \label{fig:app_motion_spikes}
\end{figure}

\begin{figure}[!htbp]
  \centering
  \includegraphics[width=0.74\linewidth]{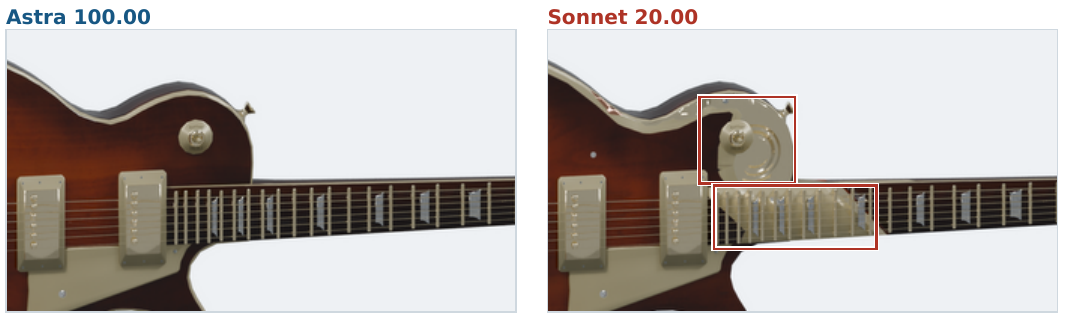}\\[-1pt]
  {\footnotesize\sffamily\textbf{(a)} UV Unwrapping-7 (Guitar): Sonnet retains 20 geometry/preservation points yet earns 0 across all three target UV regions.}\\[2pt]
  \includegraphics[width=0.74\linewidth]{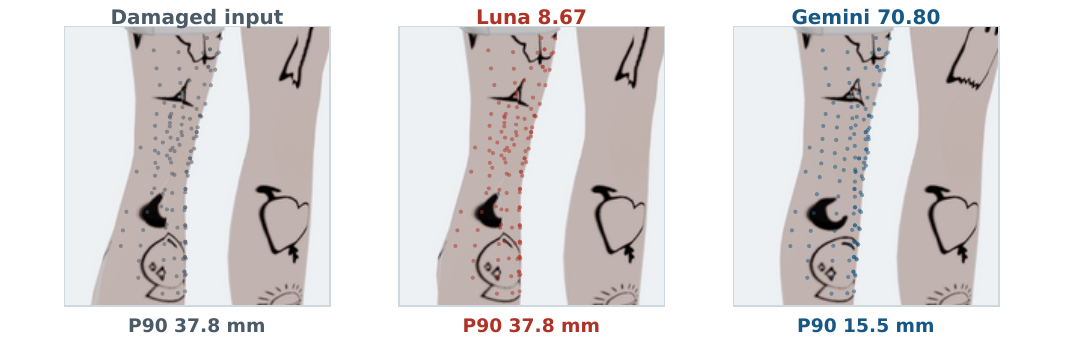}\\[-1pt]
  {\footnotesize\sffamily\textbf{(b)} Surface Repair-6 (Eve shin, 128 vertices): Luna leaves raw 37.8\,mm P90 error untouched; Argon reduces it to 15.5\,mm.}\\[2pt]
  \includegraphics[width=0.74\linewidth]{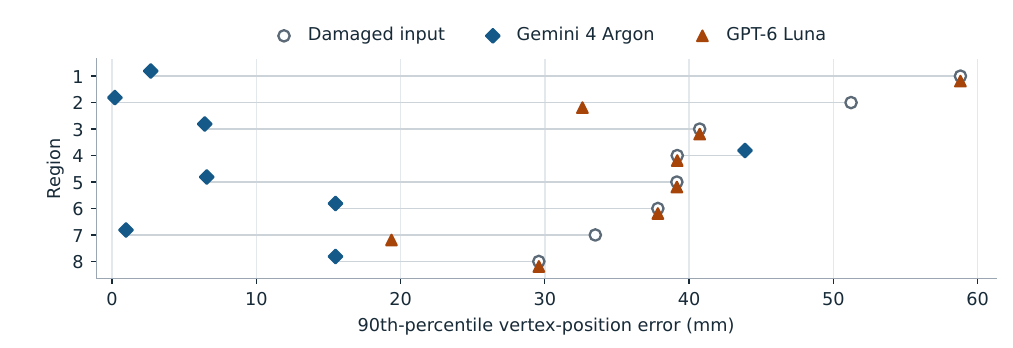}\\[-1pt]
  {\footnotesize\sffamily\textbf{(c)} Surface Repair-6 per-region P90 error: Argon fixes 7 regions (region~2: $51.2 \to 0.2$\,mm) yet regresses region~4 ($39.2 \to 43.9$\,mm).}
  \caption{\textbf{Residual-defect diagnostics in UV and topology-preserving surface repair (T3.1, T2.3).}
  Low-scoring submissions earn partial preservation credit by leaving intact areas untouched while failing to fix damaged target regions; even strong repairs exhibit localized per-region regressions.}
  \label{fig:app_repair_defects}
\end{figure}

Figures~\ref{fig:app_retargeting_root}--\ref{fig:app_repair_defects} present the five detailed visual diagnostics underlying Section~\ref{sec:residual_defects} across motion/retargeting and UV/surface repair defects.

\clearpage
\section{Qualitative Gallery Across All 20 Tracks}
\label{app:qualitative}

\begin{figure}[!htbp]
  \centering
  \includegraphics[width=0.98\linewidth]{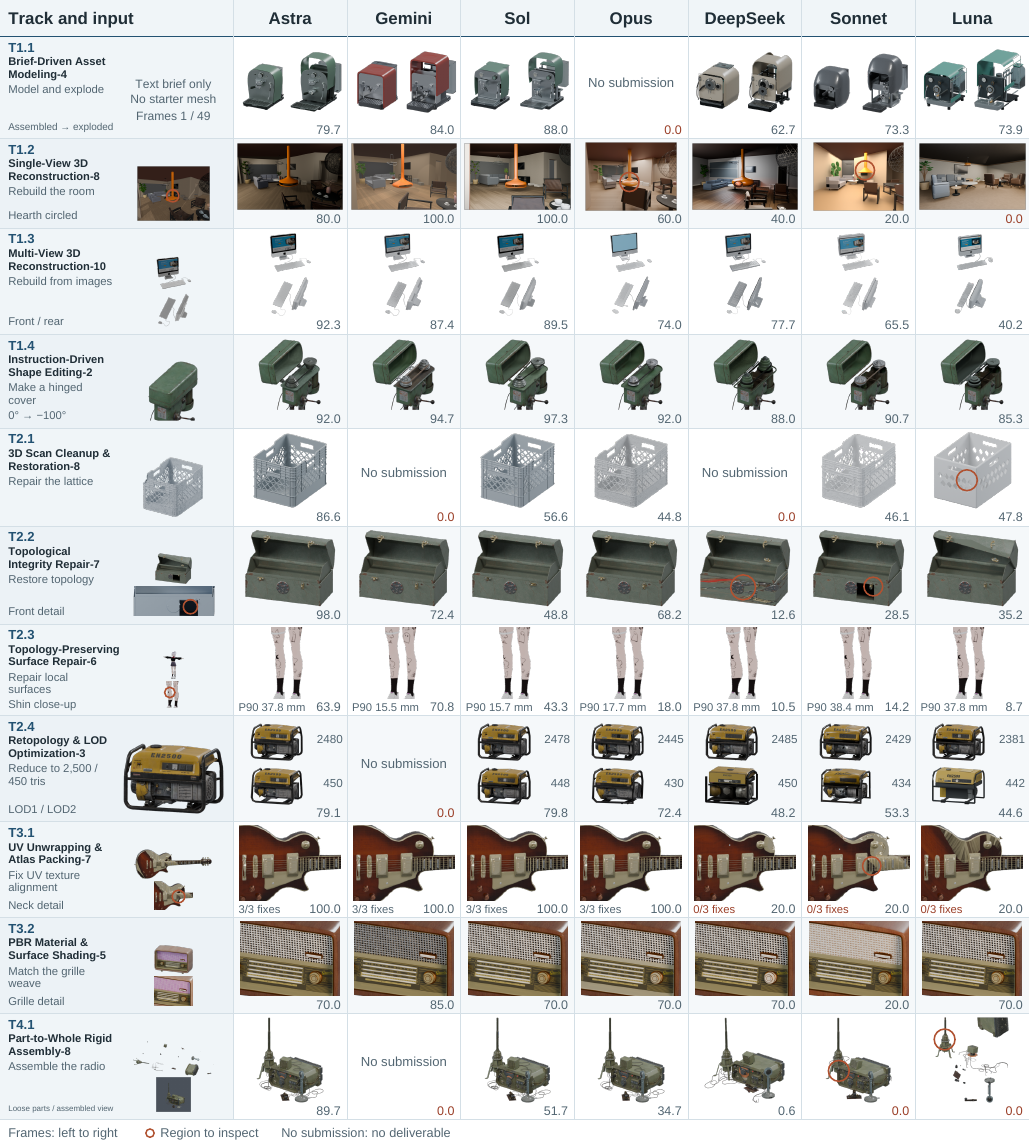}
  \caption{\textbf{Representative qualitative comparisons across T1.1--T4.1} (3D Modeling \& Reconstruction, Mesh Repair \& Optimization, Surface/UV/LookDev, and Part-to-Whole Rigid Assembly).}
  \label{fig:supp:qualitative_assets}
\end{figure}

\begin{figure}[!htbp]
  \centering
  \includegraphics[width=0.98\linewidth]{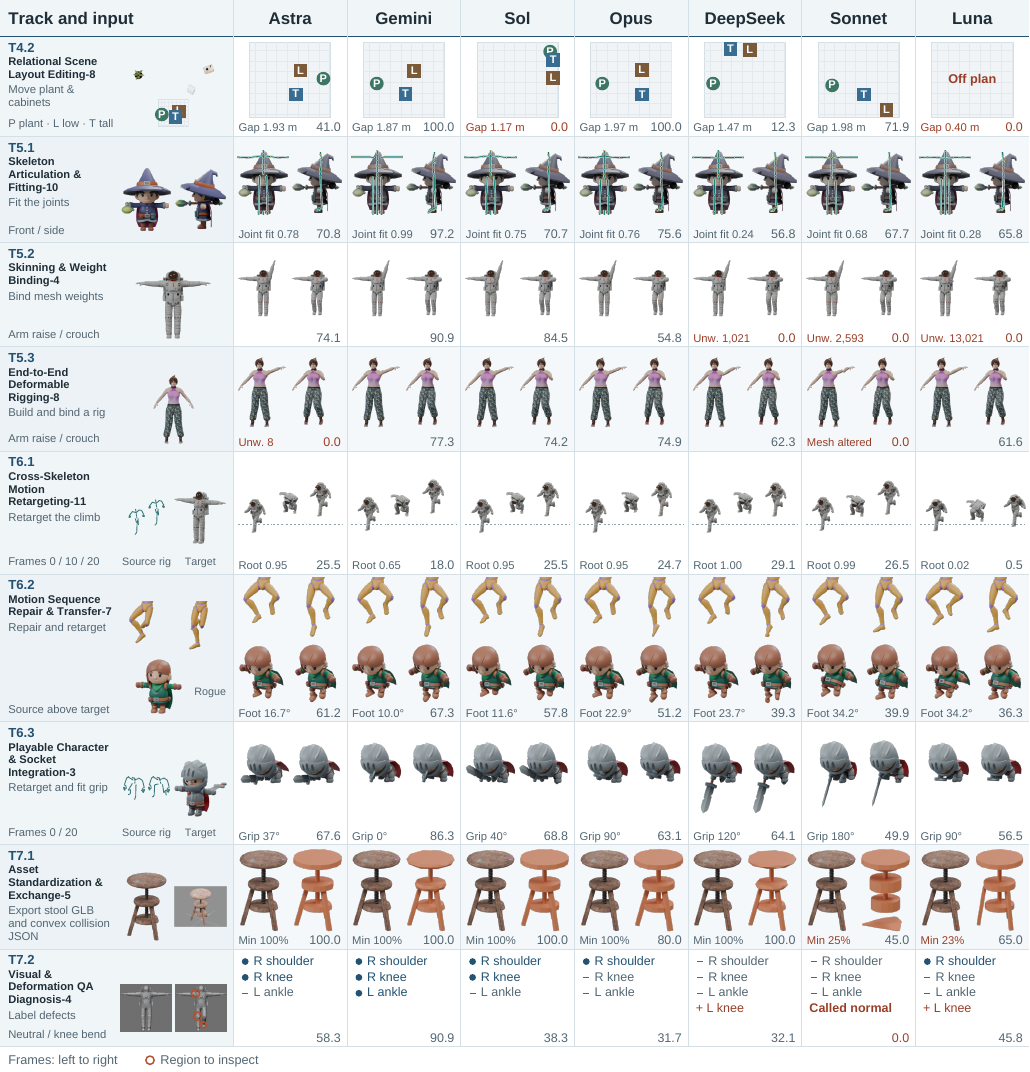}
  \caption{\textbf{Representative qualitative comparisons across T4.2--T7.2} (Relational Scene Layout, Character Rigging \& Skinning, Animation \& Motion Integration, and Pipeline Standardization \& QA).}
  \label{fig:supp:qualitative_motion}
\end{figure}

Figures~\ref{fig:supp:qualitative_assets} and~\ref{fig:supp:qualitative_motion} present one representative Task from each of the 20 Tracks across all seven Domains in \ba{}. Tasks were chosen to illustrate salient quality differences and recurring structural or visual defects across models. Each row displays the public input alongside deliverables from all seven frontier systems with their final evaluator scores (0--100) and diagnostic callouts.

\clearpage

\end{document}